\pdfoutput=1
\documentclass{article}

\usepackage{iclr2027_conference,times}

\usepackage{amsmath,amsfonts,bm}

\def\eqref#1{equation~\ref{#1}}

\def\1{\bm{1}}

\DeclareMathAlphabet{\mathsfit}{\encodingdefault}{\sfdefault}{m}{sl}
\SetMathAlphabet{\mathsfit}{bold}{\encodingdefault}{\sfdefault}{bx}{n}

\usepackage{xcolor}
\usepackage{colortbl}
\usepackage{graphicx}
\usepackage{booktabs}
\usepackage{pifont}
\usepackage{url}

\definecolor{linkblue}{rgb}{0.0, 0.25, 0.55}
\usepackage[colorlinks=true,linkcolor=linkblue,citecolor=linkblue,urlcolor=linkblue]{hyperref}

\definecolor{rankfirst}{rgb}{0.96,0.57,0.58}
\definecolor{ranksecond}{rgb}{0.98,0.78,0.57}
\definecolor{rankthird}{rgb}{1.0,1.0,0.56}
\newcommand{\rankfirst}[1]{\cellcolor{rankfirst}#1}
\newcommand{\ranksecond}[1]{\cellcolor{ranksecond}#1}
\newcommand{\rankthird}[1]{\cellcolor{rankthird}#1}

\title{MultiLive: On-Policy Distillation of\\ Video and Multi-View Priors for\\ Multi-View Video Generation}

\iclrfinalcopy

\author{%
Yifan Niu\textsuperscript{1,2,$*$},\; Yang-Tian Sun\textsuperscript{1,3,$*$,$\dagger$},\; Haoran Feng\textsuperscript{1,4}, \\
\textbf{Lu Sheng\textsuperscript{2},\; Yan-Pei Cao\textsuperscript{1,{\scriptsize\ding{41}}},\; Zehuan Huang\textsuperscript{1,{\scriptsize\ding{41}},$\dagger$}} \\[4pt]
\normalfont $^{1}$VAST \quad $^{2}$BUAA \quad $^{3}$HKU \quad $^{4}$THU \\[2pt]
\normalfont {\small $^{*}$Equal contribution \quad $^{\text{\scriptsize\ding{41}}}$Corresponding authors \quad $^{\dagger}$Project leads} \\[3pt]
\normalfont {\small Project Page: \url{https://vast-eden.ai/?p=multilive}} \\
\normalfont {\small Code: \url{https://github.com/VAST-AI-Research/MultiLive}}
}

\begin{document}

\maketitle

\begingroup
\centering
\includegraphics[width=\linewidth]{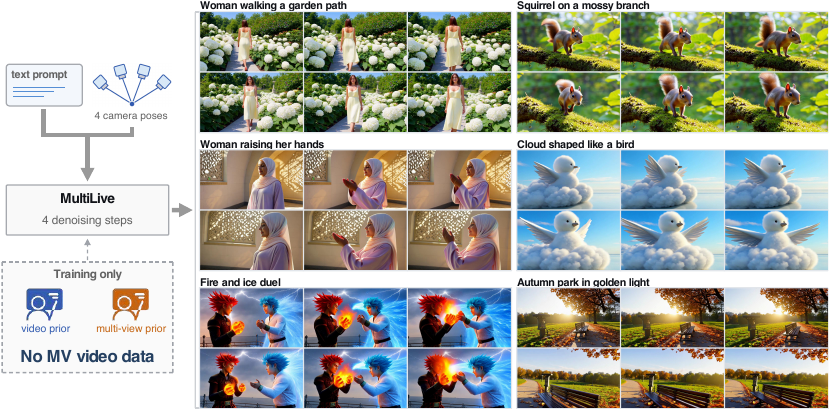}
\makeatletter\def\@captype{figure}\makeatother
\caption{\textbf{Multi-view video generation without multi-view video training data.}
Six scenes generated by \textsc{MultiLive} from text prompts, covering diverse content and styles.
Video and multi-view teachers guide motion and geometry only during training.
\textsc{MultiLive} jointly generates four synchronized views in 4 denoising steps; only two views are shown here due to space constraints.}
\label{fig:teaser}
\endgroup
\vspace{0.2em}

\begin{abstract}
Multi-view video generation aims to synthesize synchronized videos of the same dynamic scene from different viewpoints.
Direct generation methods face a shortage of synchronized training data, while combining monocular videos and static multi-view images provides only separate supervision for motion and geometry.
Geometry-guided methods rely on estimated depth or 3D proxies, whose errors can compromise cross-view consistency.
We propose \textsc{MultiLive}, an on-policy dual-teacher distillation framework that combines separately learned video and multi-view priors in a single generator.
Our key idea is to concurrently match the temporal and multi-view distributions of the student's own generations to these complementary priors.
The video teacher guides motion within each monocular video, while the multi-view teacher guides geometry and appearance across synchronized views.
Both distribution-matching objectives update the student using the same generated sample, encouraging the two capabilities to remain compatible as the scene evolves without explicit 3D reconstruction.
Extensive experiments demonstrate that \textsc{MultiLive} achieves high visual quality, strong cross-view consistency, and coherent temporal dynamics without multi-view video training data, using only 4 denoising steps at inference.
\end{abstract}

\section{Introduction}

Multi-view video, often represented as $\{\mathcal{I}_{i,j} \mid i = 1,\ldots,V,\; j = 1,\ldots,T_{\mathrm{rgb}}\}$, describes synchronized videos of the same dynamic scene from different viewpoints. Here, $V$ denotes the number of viewpoints, and $T_{\mathrm{rgb}}$ denotes the number of RGB frames.
This requires both cross-view and temporal consistency.
At each time step, the scene's geometry and appearance should be consistent across views.
Within each video, motion should be coherent, and objects should maintain a consistent appearance and identity over time.
Such consistency is essential for applications such as virtual cinematography, dynamic 3D/4D content creation, and embodied world models~\citep{chen2026full,yin2025splat4d,wu2025multiworld,sun2026prismaworld,solaris2026}.

Existing approaches generally fall into two categories.
\emph{Joint view--time diffusion models} represent all camera streams as a \(T_{\mathrm{rgb}}\times V\) grid and couple them through cross-view attention or synchronization layers, jointly modeling correspondence across cameras and dynamics within each stream~\citep{bai2024syncammaster,xu2024cavia,wang20254real,li2024vividzoo, yang2025diffusion,sun2026stereo}.
However, synchronized multi-view video data are extremely scarce and difficult to acquire for most real-world scenes. Consequently, methods directly fine-tuning pretrained video models on limited synthetic multi-view video datasets often lead to restricted scene diversity.
Another branch, \emph{geometry-guided methods}, adopts a cascaded pipeline: it first generates a monocular video $\{\mathcal{I}_{1,j} \mid j = 1,\ldots,T_{\mathrm{rgb}} \}$, estimates its depth to construct a coarse 3D proxy, and then renders or warps the proxy into the target viewpoints for a video diffuser to fill disocclusions and refine appearance~\citep{park2026zero4d,jeong2025reangle,ren2025gen3c,fiebelman2026mv}.
In this procedure, errors in the estimated depth or 3D proxy can project content to incorrect image locations, while occlusions and non-rigid motion leave newly visible regions without reliable observations, forcing the diffusion model to hallucinate their appearance and weakening cross-view consistency.

To alleviate the scarcity of synchronized multi-view video data, several methods~\citep{bai2024syncammaster, wu2025cat4d} augment training with multi-view images and monocular videos. Conceptually, this strategy collapses the temporal dimension $T_{\mathrm{rgb}}$ and the viewpoint dimension ${V}$ of a predicted multi-view video, and thereby replaces supervision of a full multi-view video with supervision of unpaired videos and static images. However, we argue that such data augmentation introduces a fundamental training–inference mismatch: during training, the model is optimized on two separately sampled sources that never form a multi-view video, whereas at inference time it is required to generate a full multi-view video in one pass.
In our experiments, this approach produces pronounced flickering and geometric distortions, degrading video quality and cross-view consistency.

We introduce \textsc{MultiLive}, whose core idea is to replace the flow-matching loss~\citep{lipman2023flowmatchinggenerativemodeling} on unpaired videos and static images with a distribution-matching objective, so that both teachers supervise the same generated multi-view video. Specifically, we propose a dual-teacher distribution-matching framework that distills separately learned video priors (e.g., Wan~\citep{wan2025}) and multi-view priors (e.g., CAT3D~\citep{gao2024cat3d}) into a unified multi-view video generator. At each training step, the student model samples multi-view videos in an on-policy manner. The video teacher regularizes the temporal dynamics of each individual view, while the multi-view teacher provides supervision on cross-view consistency at each time step. This design enables every generated multi-view video to satisfy both priors simultaneously, even without access to synchronized multi-view video data, thereby avoiding the train–inference mismatch.

To support this dual-teacher learning, we introduce a shared fake-score model that provides the score estimates for the two teacher objectives through two branch-specific forward passes, each paired with its teacher's target distribution.
We further train the multi-view model on synchronized multi-view images encoded with the causal Wan VAE at all latent positions, enabling supervision for both image-latent and video-latent student slices.
Together, these designs enable temporally coherent and geometrically consistent multi-view video generation without requiring synchronized multi-view videos for training.

Extensive experiments demonstrate that \textsc{MultiLive} improves visual quality and cross-view synchronization while maintaining temporal coherence.
The model exhibits strong generalization across diverse real-world scenes and subjects, producing photorealistic videos with natural motion and strong text--video alignment.
These results are achieved without multi-view video training data, with a single distilled generator producing all views jointly in only 4 denoising steps.

Our contributions can be summarized as follows:
\begin{itemize}
    \item We propose \textsc{MultiLive}, which combines separately learned video and multi-view priors to generate multi-view videos without synchronized multi-view video training data.
    \item We introduce an on-policy dual-teacher distribution-matching objective. The two teachers supervise monocular videos and synchronized multi-view images extracted from the same student-generated sample, encouraging temporal and cross-view consistency.
    \item Experiments demonstrate improved visual quality and cross-view consistency while maintaining temporal coherence, with all views generated jointly in only 4 denoising steps.
\end{itemize}

\section{Method}

We aim to enable multi-view video generation through dual-teacher distribution matching along the spatial and temporal dimensions, respectively.
To this end, building upon distribution matching distillation (Section \ref{sec:dmd}), we propose \textsc{MultiLive}, which integrates two complementary distribution priors into one unified generative model (Section \ref{sec:dual-teacher}):
one for temporal coherence and dynamics, denoted  as \(p_{\mathsf T,\tau}^{\mathrm{vid}}(\cdot\mid\mathbf c)\), and the other for cross-view consistency, denoted as \(p_{\mathsf T,\tau}^{\mathrm{mv}}(\cdot\mid\mathbf c,\boldsymbol\Pi)\). Here $\mathsf{T}$ denotes the teacher model, $\mathbf c$ represents the text condition, and $\boldsymbol{\Pi}$ denotes the camera condition.

\begin{figure}[t]
    \centering
    \includegraphics[width=\linewidth]{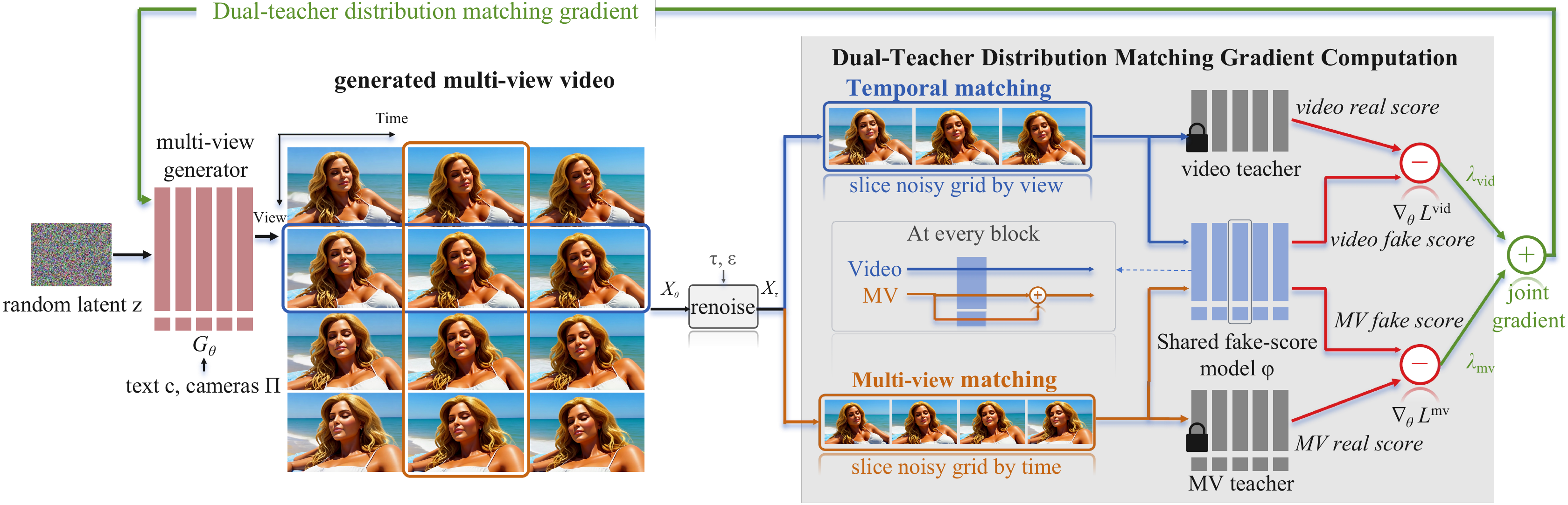}
    \caption{\textbf{Overview of \textsc{MultiLive}.} A camera-aware generator produces a shared multi-view latent grid. The video and multi-view teachers process per-view temporal trajectories and synchronized view slices, respectively, while a shared fake-score model estimates the student scores.}
    \label{fig:dual-teacher-pipeline}
\end{figure}

\subsection{Preliminaries: Distribution Matching Distillation}
\label{sec:dmd}

Distribution matching distillation (DMD)~\citep{yin2024onestep,yin2024improved} trains a few-step generator by matching the distribution of its noised outputs to that of a frozen diffusion teacher, rather than imitating individual denoising trajectories.
Let \(\mathbf{c}\) denote the conditioning signal.
Given \(\mathbf z\sim\mathcal{N}(\mathbf 0,\mathbf I)\), the student generator \(G_\theta\) produces \(\hat{\mathbf x}_0=G_\theta(\mathbf z,\mathbf c)\), which is perturbed as
\begin{equation}
\label{eq:forward-noising}
  \mathbf x_\tau
  =
  \Psi_\tau(\hat{\mathbf x}_0,\boldsymbol\epsilon)
  =
  \alpha_\tau\hat{\mathbf x}_0+\sigma_\tau\boldsymbol\epsilon,
  \qquad
  \boldsymbol\epsilon\sim\mathcal{N}(\mathbf 0,\mathbf I).
\end{equation}
For our rectified-flow teachers, \((\alpha_\tau,\sigma_\tau)=(1-\tau,\tau)\).

For fixed \(\tau\) and \(\mathbf c\), let \(p_{\theta,\tau}(\cdot\mid\mathbf c)\) denote the distribution of \(\mathbf x_\tau\) induced by the current generator and the perturbation noise, and let \(p_{\mathsf T,\tau}(\cdot\mid\mathbf c)\) denote the corresponding
noised distribution of the frozen teacher. 
Because \(\hat{\mathbf{x}}_0\) is sampled from the current generator, DMD is on-policy: the fake-score model and the DMD gradient are evaluated on the student's current outputs. 
This keeps the distillation signal aligned with the student's evolving distribution and reduces train--inference mismatch.
DMD minimizes the reverse KL
\begin{equation}
  \mathcal{L}_{\mathrm{DMD}}
  =
  \mathrm{KL}\bigl(
      p_{\theta,\tau}(\,\cdot\mid\mathbf c)
      \,\Vert\,
      p_{\mathsf T,\tau}(\,\cdot\mid\mathbf c)
  \bigr),
\end{equation}
with \(\tau\) sampled during training. In the score formulation,
\begin{equation}
  \nabla_{\theta}\mathcal{L}_{\mathrm{DMD}}
  \simeq
  \mathbb{E}\left[
      w_{\tau}\alpha_{\tau}
      \left(
          s_{\phi}(\mathbf{x}_{\tau},\tau,\mathbf{c})
          -
          s_{\mathsf T}(\mathbf{x}_{\tau},\tau,\mathbf{c})
      \right)^{\top}
      \frac{\partial\hat{\mathbf{x}}_0}{\partial\theta}
  \right],
\end{equation}
where \(s_{\mathsf{T}}\) is the score of the frozen teacher distribution, \(s_{\phi}\) is an online estimate of the score of the current student, and \(w_{\tau}\) is a time-dependent DMD weight.

For a rectified-flow velocity prediction \(v_\eta\), we obtain the denoised prediction and the corresponding score as
\[
  d_\eta=\mathbf{x}_\tau-\tau v_\eta,
  \qquad
  s_\eta(\mathbf{x}_\tau,\tau)
  =
  \frac{(1-\tau)d_\eta-\mathbf{x}_\tau}{\tau^2}.
\]
The latter is trained on detached student samples with
\begin{equation}
  \mathcal{L}_{\mathrm{fake}}
  =
  \mathbb{E}\left[
      \left\|
          D_{\phi}(\mathbf{x}_{\tau},\tau,\mathbf{c})
          -
          \operatorname{sg}\!\left[\hat{\mathbf{x}}_0\right]
      \right\|_2^2
  \right],
\end{equation}
where \(\operatorname{sg}[\cdot]\) denotes stop-gradient.
Here \(D_{\phi}\) is the denoised prediction \(d_{\phi}\) in the conversion above;
teacher velocities are converted to \(d_{\mathsf T}\) in the same way before mapping to scores.
Training alternates between updating the student with the DMD gradient and updating the fake-score model with this denoising loss.
In the next section, we apply this construction to the temporal and multi-view readouts of the same student-generated sample.

\subsection{Dual-Teacher Distribution Matching over Spatio-Temporal Slices}
\label{sec:dual-teacher}

\textbf{Shared Student Sample.}
Following common practice in video generation~\citep{wan2025}, we represent a multi-view video in a compact latent space as
\(\hat{\mathbf X}_0\equiv\{\hat{\mathbf x}_{s,v}\}_{s=1,v=1}^{T,V}\),
where $s$ indexes time, $v$ indexes the viewpoint, and each \(\hat{\mathbf x}_{s,v}\) contains the spatial latent grid at that time and viewpoint.
Our goal is to train a generative model $G_\theta$ such that \(\hat{\mathbf X}_0=G_\theta(\mathbf z,\mathbf c,\boldsymbol\Pi)\) in one on-policy rollout:
\[
\hat{\mathbf X}_0=G_\theta(\mathbf z,\mathbf c,\boldsymbol\Pi),
\qquad \mathbf z\sim\mathcal N(\mathbf 0,\mathbf I),
\]
As illustrated in Figure~\ref{fig:dual-teacher-pipeline}, the two teachers inspect different deterministic readouts of this shared sample. This brings the two separately learned priors together to jointly guide the student's own multi-view generations, which constitutes a fundamental distinction between our method and prior approaches that directly use multi-view images or monocular videos for data augmentation, e.g.~\citep{bai2024syncammaster}.

\textbf{Temporal and Multi-View Readouts.}
The generated multi-view video is first partitioned into different slices to accommodate the corresponding teacher priors.
Define the video and multi-view readout operators by
\begin{equation}
R_{\mathrm{vid}}(\mathbf X)
    =\left\{\mathbf x_{1:T,v}\right\}_{v=1}^{V},
\qquad
R_{\mathrm{mv}}(\mathbf X)
    =\left\{\mathbf x_{s,1:V}\right\}_{s=1}^{T}.
\end{equation}
The first readout contains one temporal trajectory for each viewpoint, whereas the second contains one synchronized set of viewpoints for each latent time position.

Following the noising construction in Eq.~\eqref{eq:forward-noising}, we perturb the shared rollout once:
\[
\hat{\mathbf X}_{\tau}
=\Psi_{\tau}(\hat{\mathbf X}_{0},\boldsymbol\epsilon)
=\alpha_{\tau}\hat{\mathbf X}_{0}+\sigma_{\tau}\boldsymbol\epsilon,
\qquad \boldsymbol\epsilon\sim\mathcal N(\mathbf 0,\mathbf I).
\]
Applying the same readout operators to this noised sample gives
\[
\hat{\mathbf X}_{\tau}^{\mathrm{vid}}=R_{\mathrm{vid}}(\hat{\mathbf X}_{\tau}),
\qquad
\hat{\mathbf X}_{\tau}^{\mathrm{mv}}=R_{\mathrm{mv}}(\hat{\mathbf X}_{\tau}),
\]

\textbf{Branch-aware student scores.} In DMD, the score estimator must describe the same noised distribution as the teacher score being matched. The two readouts here induce distributions in different spaces: \(\hat{\mathbf X}_{\tau}^{\mathrm{vid}}\) contains per-view temporal trajectories, whereas \(\hat{\mathbf X}_{\tau}^{\mathrm{mv}}\) contains synchronized view sets and uses camera conditioning. Their score fields therefore encode different dependencies and cannot be represented by one undifferentiated score (see Section~\ref{sec:branch-aware-score} for ablation). We estimate the two fields separately, using \(s_{\phi,\mathrm{vid}}\) for the video readout and \(s_{\phi,\mathrm{mv}}\) for the multi-view readout, and match each estimate only to its corresponding teacher score.

Let \(p_{\theta,\tau}^{\mathrm{vid}}\) and
\(p_{\theta,\tau}^{\mathrm{mv}}\) denote the noised distributions induced by
the two branch-level readouts of the on-policy student.
The corresponding teacher distributions are
\(p_{\mathsf T,\tau}^\mathrm{vid}(\cdot\mid\mathbf c)\) and
\(p_{\mathsf T,\tau}^\mathrm{mv}(\cdot\mid\mathbf c,\boldsymbol\Pi)\).
We match these distributions with
\begin{equation}
\label{eq:dual}
\mathcal{L}_{\mathrm{dual}}
=
\lambda_{\mathrm{vid}}\,
\mathrm{KL}\!\left(
p_{\theta,\tau}^{\mathrm{vid}}
\,\Vert\,
p_{\mathsf T,\tau}^{\mathrm{vid}}
\right)
+
\lambda_{\mathrm{mv}}\,
\mathrm{KL}\!\left(
p_{\theta,\tau}^{\mathrm{mv}}
\,\Vert\,
p_{\mathsf T,\tau}^{\mathrm{mv}}
\right).
\end{equation}
Here the expectation over \(\tau,\mathbf c,\boldsymbol\Pi\) is implicit,
and \(\lambda_{\mathrm{vid}}\) and \(\lambda_{\mathrm{mv}}\) weight the two
branches. 
Equation~\eqref{eq:dual} matches the temporal and synchronized multi-view distributions
induced by these two readouts, rather than directly specifying a full joint
distribution over all times and views.
Both terms are evaluated on readouts of the same student-generated
multi-view latent video and optimized on-policy using samples from the
current generator, providing simultaneous feedback for temporal and
cross-view compatibility on each generated sample.

In implementation, the corresponding branch-level score residuals are
\begin{align}
\mathbf r_{\mathrm{vid}}
&=
s_{\phi,\mathrm{vid}}(\hat{\mathbf X}_{\tau}^{\mathrm{vid}},\tau;\mathbf c)
-
s_{\mathsf T,\mathrm{vid}}(\hat{\mathbf X}_{\tau}^{\mathrm{vid}},\tau;\mathbf c),
\\
\mathbf r_{\mathrm{mv}}
&=
s_{\phi,\mathrm{mv}}(\hat{\mathbf X}_{\tau}^{\mathrm{mv}},\tau;\mathbf c,\boldsymbol\Pi)
-
s_{\mathsf T,\mathrm{mv}}(\hat{\mathbf X}_{\tau}^{\mathrm{mv}},\tau;\mathbf c,\boldsymbol\Pi).
\end{align}
Each residual is pulled back through its corresponding branch and applied to the same generator parameters:
\begin{equation}
\nabla_{\theta}\mathcal{L}_{\mathrm{dual}}
\simeq
\mathbb{E}\left[
\lambda_{\mathrm{vid}}w_{\mathrm{vid}}\alpha_{\tau}
\mathbf r_{\mathrm{vid}}^{\top}
\frac{\partial\hat{\mathbf X}_{0}^{\mathrm{vid}}}{\partial\theta}
+
\lambda_{\mathrm{mv}}w_{\mathrm{mv}}\alpha_{\tau}
\mathbf r_{\mathrm{mv}}^{\top}
\frac{\partial\hat{\mathbf X}_{0}^{\mathrm{mv}}}{\partial\theta}
\right].
\end{equation}
Here \(w_{\mathrm{vid}}\) and \(w_{\mathrm{mv}}\) are effective branch-specific
DMD weights, and \(\alpha_{\tau}\) is the signal coefficient of the noise schedule.
Both residuals are taken from complementary readouts of the same \(\hat{\mathbf X}_0\) and back-propagated to the same \(\theta\). 
Thus, each generator update receives simultaneous feedback from both branches, encouraging compatibility between the temporal and cross-view constraints.

\textbf{Model Updating Mechanism.} Training alternates between score-estimator updates and student updates. Given the current rollout and its two noised readouts, we detach the student outputs and update the branch-specific denoising predictors with
\begin{align}
\mathcal L_{\mathrm{fake}}^{\mathrm{vid}}
&=
\mathbb E\!\left[
\left\|
D_{\phi_{\mathrm{vid}}}(\hat{\mathbf X}_{\tau}^{\mathrm{vid}},\tau,\mathbf c)
-\operatorname{sg}[\hat{\mathbf X}_{0}^{\mathrm{vid}}]
\right\|_2^2
\right],\\
\mathcal L_{\mathrm{fake}}^{\mathrm{mv}}
&=
\mathbb E\!\left[
\left\|
D_{\phi_{\mathrm{mv}}}(\hat{\mathbf X}_{\tau}^{\mathrm{mv}},\tau,\mathbf c,\boldsymbol\Pi)
-\operatorname{sg}[\hat{\mathbf X}_{0}^{\mathrm{mv}}]
\right\|_2^2
\right].
\end{align}
The score estimators are updated by minimizing their respective losses while \(\theta\) is held fixed. We then freeze both score estimators and the two teachers, and update \(\theta\) with the dual DMD gradient above. After the student update, a fresh on-policy rollout is generated and the same two-step procedure is repeated, so the score estimates continue to track the student's evolving branch distributions.
Section~\ref{sec:geometry-aware-adapter} describes how the two branch forwards are realized by the adapter-augmented network.

\begin{figure}[!t]
    \centering
    \includegraphics[width=\linewidth]{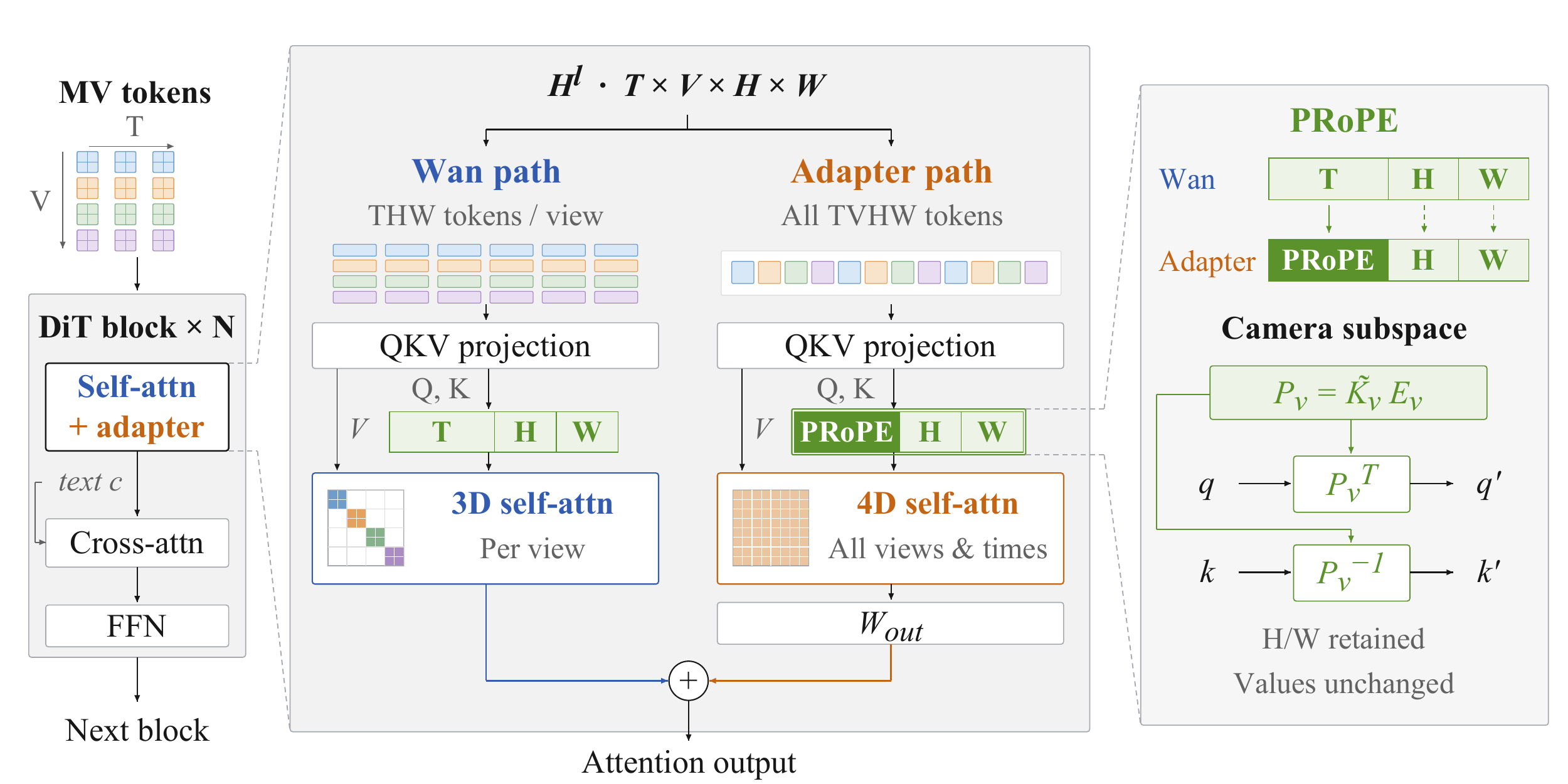}
    \caption{\textbf{Geometry-Aware Adapter.} The adapter augments Wan with joint spatio-temporal attention and camera-conditioned PRoPE while retaining Wan's per-view temporal path.}
    \label{fig:geometry-aware-adapter}
\end{figure}

\subsection{Network Architecture}
\label{sec:geometry-aware-adapter}

To encode video frames and multi-view observations within a shared latent space for dual-teacher distillation, we adopt a geometry-aware adapter architecture. Specifically, we use a pretrained video diffusion model as the backbone and augment it with a geometry adapter dedicated to multi-view generation.

\paragraph{Geometry-Aware Adapter}
As shown in Figure~\ref{fig:geometry-aware-adapter}, 
the Geometry-Aware Adapter realizes the two teacher roles within one
adapter-augmented backbone. The original per-view Wan path preserves temporal
modeling, while a camera-conditioned residual path adds cross-view interaction.
At attention block \(\ell\), with features \(\mathbf H^\ell\), the two execution modes are
\begin{equation}
\begin{aligned}
\operatorname{Attn}_{\mathrm{vid}}^{\ell}(\mathbf H^{\ell})
&=\mathcal A_{\mathrm{Wan}}^{\ell}(\mathbf H^{\ell}), \\
\operatorname{Attn}_{\mathrm{mv}}^{\ell}(\mathbf H^{\ell};\boldsymbol\Pi)
&=\mathcal A_{\mathrm{Wan}}^{\ell}(\mathbf H^{\ell})
+\mathbf W_{\mathrm{out}}^{\ell}
 \mathcal A_{\mathrm{adapt}}^{\ell}(\mathbf H^{\ell};\boldsymbol\Pi).
\end{aligned}
\end{equation}
Here \(\mathcal A_{\mathrm{Wan}}^{\ell}\) operates on the per-view temporal
layout, whereas \(\mathcal A_{\mathrm{adapt}}^{\ell}\) attends over the joint
$T\times V\times H\times W$ grid, with residual output projection
\(\mathbf W_{\mathrm{out}}^\ell\). Camera calibration enters only the adapter
through PRoPE~\citep{li2025cameras}. The video teacher and its paired score
forward use the video-native mode; the multi-view teacher, its paired score
forward, and the student use the multi-view-native mode. The two student-score
forwards \emph{share backbone parameters} through this adapter architecture while
estimating scores separately in their respective readout spaces.
PRoPE transformations and initialization are detailed in
Appendix~\ref{app:adapter-details}.

\paragraph{Causal-Latent Multi-View Teacher}
\label{sec:mv-prior-construction}

The causal Wan VAE represents the first latent position as an image latent and
later positions as video latents. A multi-view teacher trained only on
synchronized image latents would therefore be mismatched with the later
student readouts. We construct teacher inputs at every latent position using
the native causal VAE.

For synchronized multi-view images
\(\mathcal I=\{\mathbf I_v\}_{v=1}^{V}\), we repeat each image along the
temporal dimension, encode it with the causal VAE, and collect the latent at
position \(q\) from all views as \(\mathbf Z_q\),
\(q\in\{1,\ldots,T\}\).
Thus, \(\mathbf Z_1\) contains image latents, whereas \(\mathbf Z_q\) for
\(q>1\) contains video latents. We train the camera-conditioned adapter on
these position-specific multi-view latents with the velocity flow-matching loss
\begin{equation}
\mathcal L_{\mathrm{MV}}(\psi)
=\mathbb E\!\left[
\left\|
F_{\bar\omega,\psi}(\Psi_\tau(\mathbf Z_q,\boldsymbol\epsilon),
\tau;\mathbf c,\boldsymbol\Pi)
-(\boldsymbol\epsilon-\mathbf Z_q)
\right\|_2^2
\right].
\end{equation}
Here \(\bar\omega\) denotes the frozen Wan backbone and \(\psi\) the trainable adapter.
After training, we freeze \(F_{\bar\omega,\psi}\) as the multi-view teacher
\(\mathsf T_{\mathrm{mv}}\). Sampling all latent positions enables it to
supervise both the first image-latent position and the later video-latent
positions used by the student. Implementation and data-construction details
are provided in Appendix~\ref{app:teacher-details}.
\section{Experiments}
\label{sec:experiments}

\vspace{-1mm}

We first describe our implementation details and evaluation protocol.
We then compare \textsc{MultiLive} with existing methods
(Section~\ref{sec:exp-comparison}), present ablation studies
(Section~\ref{sec:exp-ablation}), and explore an application to
action-conditioned world modeling
(Section~\ref{sec:applications}).

\vspace{-0.5mm}
\paragraph{Implementation Details.}
We build \textsc{MultiLive} on Wan2.1-1.3B~\citep{wan2025}. Its backbone serves as the video teacher, with its parameters kept frozen throughout training. To equip it with multi-view generation capability, we augment the backbone with a Geometry-Aware Adapter, as described in Section~\ref{sec:geometry-aware-adapter}. The Geometry-Aware Adapter is trained on DL3DV~\citep{ling2024dl3dv} for 10,000 iterations.
We then initialize both the student
and fake-score model from this teacher and fully fine-tune them for 2,000
distillation iterations, keeping both teachers frozen. Both stages use
eight A800 GPUs, with per-GPU batch sizes of four and one, respectively.
The distilled student jointly generates all views in four denoising steps.
Additional implementation details are provided in the supplementary materials.

\vspace{-0.5mm}
\paragraph{Evaluation Setup.}
We evaluate all methods using the same 100 prompts
from MovieGenBench~\citep{polyak2024movie}. For each prompt we randomly sample a
four-view camera rig from the SynCamVideo validation set.
\textsc{MultiLive} generates all four views jointly in one pass.
Four-view evaluations use 81-frame views at 480P and 16~FPS.
Details of camera sampling, pose conversion,
and baseline-specific processing are provided in the supplementary materials.

\vspace{-0.5mm}
\paragraph{Metrics.}
Following~\citet{bai2024syncammaster}, we evaluate per-view quality and cross-view
synchronization, and assess camera accuracy. For per-view
quality, we evaluate
FID~\citep{heusel2018ganstrainedtimescaleupdate},
FVD~\citep{unterthiner2019accurategenerativemodelsvideo}, and
CLIP~\citep{radford2021learningtransferablevisualmodels} similarity through
CLIP-T for frame--text alignment and CLIP-F for adjacent-frame consistency.
For synchronization,
we report Mat.\ Pix., the number of confidently matched pixels between
synchronized views obtained using GIM~\citep{shen2024gim}, along with
FVD-V~\citep{xie2024sv4d,yao2024sv4d2} and CLIP-V~\citep{kuang2024cvd}, which measures
CLIP similarity across views at the same timestamp. For camera accuracy,
we estimate camera poses using VGGT~\citep{wang2025vggt} and report
RotErr and TransErr~\citep{he2024cameractrl}. These measure the mean
geodesic rotation error and mean angular error in translation direction,
respectively, both in degrees. We also include
VBench~\citep{huang2024vbench} scores in Table~\ref{tab:vbench} and
evaluate efficiency using the number of denoiser evaluations, denoted NFE,
and generation latency, both reported for a two-view pass.

\vspace{-1mm}
\subsection{Comparison with Existing Methods}
\label{sec:exp-comparison}

\vspace{-1mm}
\paragraph{Baselines.}
We compare with SynCamMaster~\citep{bai2024syncammaster}
(Wan2.1 version), a joint view--time diffusion model that generates
all views directly from text. We also include
ReCamMaster~\citep{bai2025recammaster} and
NeoVerse~\citep{yang2026neoverse} as video re-rendering baselines.
Both synthesize videos from new viewpoints given a source video.
NeoVerse uses estimated geometry to guide re-rendering. We give both the same randomly chosen \textsc{MultiLive} view as source and evaluate only their re-rendered outputs, so that the two re-renderers share content. This is not a matched comparison to text-to-multi-view generation: \textsc{MultiLive} produces all views from text and cameras, with no source video.

\begin{table}[t]
\centering
\caption{\textbf{Quantitative Comparison.} Multi-view video generation on 100 prompts, with four 81-frame
views at 480P. NFE and latency are for a two-view pass. ReCamMaster and NeoVerse are video-to-video re-rendering
methods, whereas SynCamMaster and \textsc{MultiLive} jointly generate views
from text and camera poses.}
\label{tab:main-results}
\small
\setlength{\tabcolsep}{3pt}
\renewcommand{\arraystretch}{1}
\resizebox{\linewidth}{!}{%
\begin{tabular}{@{}lcccc|cc|ccc|cc@{}}
\toprule
& \multicolumn{4}{c|}{Per-View Quality}
& \multicolumn{2}{c|}{Camera Accuracy}
& \multicolumn{3}{c|}{View Synchronization}
& \multicolumn{2}{c}{Efficiency} \\
\cmidrule(lr){2-5}\cmidrule(lr){6-7}\cmidrule(lr){8-10}\cmidrule(lr){11-12}
Method
& FID $\downarrow$
& FVD $\downarrow$
& CLIP-T $\uparrow$ & CLIP-F $\uparrow$
& RotErr $\downarrow$ & TransErr $\downarrow$
& Mat.\ Pix.\ (K) $\uparrow$ & FVD-V $\downarrow$ & CLIP-V $\uparrow$
& NFE $\downarrow$ & Lat.\ (s) $\downarrow$ \\
\midrule
ReCamMaster
& \rankfirst{108.25} & \ranksecond{117.91} & \ranksecond{28.59} & 98.77
& \ranksecond{8.72} & 18.69
& \rankfirst{477.39} & \ranksecond{25.83} & \ranksecond{97.13} & 50 & 998.40 \\
NeoVerse
& 119.43 & 132.12 & 26.46 & 97.12
& 14.87 & \rankfirst{16.92}
& 250.03 & 52.92 & 88.45 & 4 & \ranksecond{86.86} \\
\midrule
SynCamMaster
& 131.34 & 129.18 & 26.23 & \ranksecond{99.45}
& \rankfirst{8.22} & 19.32
& 213.76 & 57.97 & 89.82 & 50 & 400.31 \\
\textsc{MultiLive}
& \ranksecond{114.67} & \rankfirst{111.32} & \rankfirst{30.67} & \rankfirst{99.69}
& 13.18 & \ranksecond{18.21}
& \ranksecond{443.26} & \rankfirst{24.79} & \rankfirst{97.91} & 4 & \rankfirst{38.12} \\
\bottomrule
\end{tabular}}
\end{table}

\vspace{-1mm}
\paragraph{Quantitative results.}
As shown in Table~\ref{tab:main-results}, \textsc{MultiLive}
outperforms SynCamMaster on all seven per-view and synchronization
metrics: it achieves better
per-view quality and stronger view synchronization, with lower FID/FVD,
higher CLIP-T/CLIP-F, more matched pixels, lower FVD-V, and higher CLIP-V.
Against the re-rendering references, ReCamMaster remains better on FID and
matched pixels, consistent with being conditioned on a source view. On camera metrics, VGGT errors remain close to the 50-step methods, with higher rotation error under four-step generation.
As shown in Table~\ref{tab:vbench},
\textsc{MultiLive} improves over SynCamMaster in aesthetic
quality, imaging quality, temporal flickering, and motion smoothness,
with small decreases in subject and background consistency.

\begin{figure}[t]
    \centering
    \includegraphics[width=\linewidth]{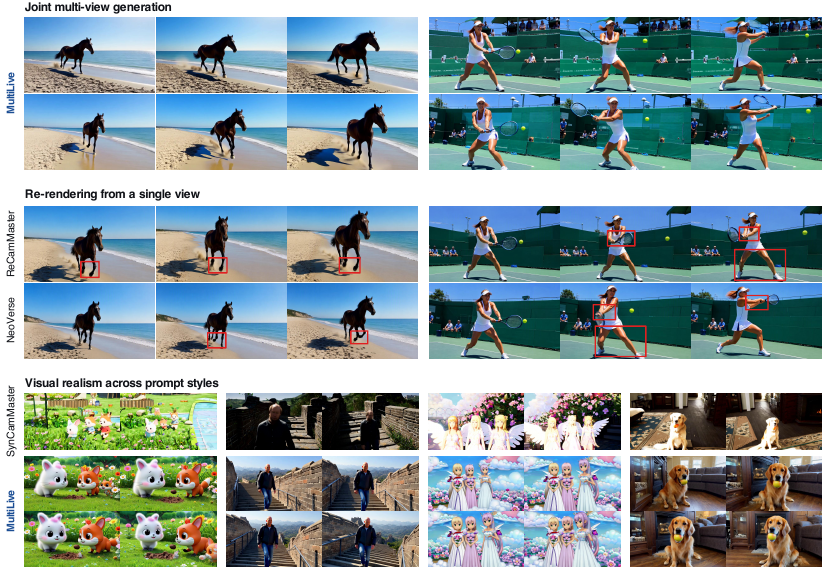}
    \caption{\textbf{Qualitative comparison of multi-view video generation.} The top panel
    shows joint generation by \textsc{MultiLive}, the middle panel compares
    video-to-video re-rendering methods, and the bottom panel illustrates
    generalization across diverse prompts.}
    \label{fig:qualitative-comparison}
\end{figure}

\vspace{-1mm}
\paragraph{Qualitative results.}
Figure~\ref{fig:qualitative-comparison} shows that \textsc{MultiLive}
maintains consistent subject appearance and coordinated motion across
views, as illustrated by the running horse and the tennis player.
ReCamMaster and NeoVerse preserve the overall source content but can
alter appearance details during re-rendering, such as the player's
clothing in the tennis example. \textsc{MultiLive} preserves these
details across jointly generated views. Compared with SynCamMaster,
our method generates more realistic videos and generalizes better across
diverse scenes and visual styles.

\vspace{-1.5mm}

\begin{table}[t]
\centering
\caption{\textbf{Comparison on VBench metrics.}}
\label{tab:vbench}
\small
\setlength{\tabcolsep}{3pt}
{%
\begin{tabular}{@{}lcccccc@{}}
\toprule
Method
& \shortstack{Subject\\Consistency $\uparrow$}
& \shortstack{Background\\Consistency $\uparrow$}
& \shortstack{Aesthetic\\Quality $\uparrow$}
& \shortstack{Imaging\\Quality $\uparrow$}
& \shortstack{Temporal\\Flickering $\uparrow$}
& \shortstack{Motion\\Smoothness $\uparrow$} \\
\midrule
ReCamMaster & 96.62 & 95.44 & \ranksecond{61.93}
& \ranksecond{68.37} & 96.48 & 98.56 \\
NeoVerse & 91.41 & 91.77 & 60.59 & 66.54 & 94.09 & 98.09 \\
\midrule
SynCamMaster & \rankfirst{98.32} & \rankfirst{98.06} & 60.85
& 68.02 & \ranksecond{98.95} & \ranksecond{99.23} \\
\textsc{MultiLive} & \ranksecond{97.68} & \ranksecond{97.01} & \rankfirst{63.51}
& \rankfirst{70.29} & \rankfirst{99.00} & \rankfirst{99.36} \\
\bottomrule
\end{tabular}}
\end{table}
\vspace{-1mm}

\paragraph{Efficiency.}
Because SynCamMaster generates two views per pass, Table~\ref{tab:main-results}
reports NFE and latency for a two-view generation.
\textsc{MultiLive} completes this pass in 38.12~s with four denoising steps,
the lowest latency among the compared methods, for up to $26.2\times$ speedup.

\vspace{-1mm}
\subsection{Ablation Studies}
\label{sec:exp-ablation}

\vspace{-0.5mm}
Table~\ref{tab:ablation} examines how the two priors are combined and
the designs that support this combination: the multi-view teacher,
generator architecture and initialization, and student-score estimation.
Full \textsc{MultiLive} serves as the common reference.

\vspace{-0.5mm}
\begin{table}[t]
\centering
\caption{\textbf{Ablation studies.} We evaluate training arrangement, multi-view teacher design and supervision,
generator initialization, and student-score estimation relative to \textsc{MultiLive}.
Mixed-data SFT uses 50 denoise steps; all other variants use 4-step
distillation. 
}
\label{tab:ablation}
\small
\setlength{\tabcolsep}{1.6pt}
\renewcommand{\arraystretch}{1}
\makeatletter
\newcommand{\ablationgroup}[2]{%
    \raisebox{\dimexpr-\numexpr#1-1\relax\dimexpr\ht\@arstrutbox+\dp\@arstrutbox\relax/2\relax}[0pt][0pt]{%
        \parbox[c]{64pt}{\raggedright\itshape #2}}}
\makeatother
\resizebox{\linewidth}{!}{%
\begin{tabular}{@{}l@{\hspace{5pt}}lc|cccc|cc|ccc@{}}
\toprule
& & \multicolumn{1}{c|}{Training}
& \multicolumn{4}{c|}{Per-View Quality}
& \multicolumn{2}{c|}{Camera Accuracy}
& \multicolumn{3}{c}{View Synchronization} \\
\cmidrule(lr){3-3}\cmidrule(lr){4-7}\cmidrule(lr){8-9}\cmidrule(lr){10-12}
Group & Variant & Train steps
& FID $\downarrow$
& FVD $\downarrow$
& CLIP-T $\uparrow$
& CLIP-F $\uparrow$
& RotErr $\downarrow$ & TransErr $\downarrow$
& Mat.\ Pix.\ (K) $\uparrow$
& FVD-V $\downarrow$
& CLIP-V $\uparrow$ \\
\midrule
\ablationgroup{5}{Training\\arrangement}
& Mixed-data SFT & 20000 & 143.64 & 132.55 & 26.39 & 97.51 & \ranksecond{8.13} & \rankthird{15.07} & 197.32 & 54.92 & 88.71 \\
& Video teacher only & 2000 & \ranksecond{113.63} & 114.37 & 28.12 & 98.74 & 24.10 & 25.53 & 157.76 & 69.66 & 85.88 \\
& MV teacher only & 2000 & 122.71 & 140.21 & 28.44 & 99.02 & \rankfirst{7.90} & \rankfirst{11.86} & 343.93 & \rankfirst{23.80} & 96.66 \\
& Video $\rightarrow$ MV & 4000 & 119.18 & 126.74 & 28.41 & \rankfirst{99.90} & \rankthird{9.64} & \ranksecond{13.27} & 321.75 & 30.86 & 95.54 \\
& MV $\rightarrow$ Video & 4000 & 115.42 & 116.81 & 28.31 & 98.68 & 17.85 & 21.46 & 233.48 & 51.37 & 91.62 \\
\midrule
\ablationgroup{3}{Multi-view\\teacher}
& Image-only, $s=1$ & 2000 & \rankfirst{110.99} & \rankthird{113.42} & 28.95 & 99.33 & 15.32 & 16.85 & 244.59 & 35.48 & 95.28 \\
& Image-only, all $T$ & 2000 & 138.21 & 151.08 & \rankthird{29.25} & \rankthird{99.58}
& 13.64 & 18.47 & 394.47 & \rankthird{25.83} & \ranksecond{97.74} \\
& Causal-latent MV teacher, $s=1$ & 2000 & 116.05 & 115.77 & 29.13 & 98.98 & 16.27 & 18.85 & 204.25 & 35.69 & 96.23 \\
\midrule
\ablationgroup{3}{Generator design\\and initialization}
& Same-time attention & 2000 & 115.02 & 137.61 & 27.54 & 96.93 & 18.73 & 23.38 & \ranksecond{423.00} & 26.25 & 96.47 \\
& Wan initialization & 2000 & 121.98 & 127.83 & \ranksecond{29.85} & 98.17 & 19.46 & 22.15 & 221.03 & 37.72 & 94.52 \\
& Wan initialization & 5000 & 116.56 & \ranksecond{112.95} & 29.23 & 99.19
& 15.94 & 19.37 & \rankthird{397.62} & 26.11 & \rankthird{97.00} \\
\midrule
\parbox[c]{64pt}{\raggedright\itshape Student-score\\estimation}
& Single joint score forward & 2000 & 160.91 & 185.29 & 24.93 & 97.96 & 18.63 & 20.82 & 249.41 & 36.70 & 95.71 \\
\midrule
\multicolumn{2}{@{}l}{Full \textsc{MultiLive}} & 2000 & \rankthird{114.67} & \rankfirst{111.32} & \rankfirst{30.67}
& \ranksecond{99.69} & 13.18 & 18.21 & \rankfirst{443.26} & \ranksecond{24.79} & \rankfirst{97.91} \\
\bottomrule
\end{tabular}}
\end{table}
\vspace{-1.5mm}

\paragraph{Training arrangement.}
Mixed-data SFT on DL3DV images and Koala-36M~\citep{wang2025koala} videos, at comparable compute to Full, produces flickering
and geometric distortions and trails Full on all per-view and synchronization metrics.
Single-teacher variants share Full's architecture and
initialization but retain only one distillation branch. Video-only
supervision preserves per-view quality but yields weak synchronization,
whereas MV-only supervision favors synchronization over video quality:
its FVD-V is slightly better than Full's, but its FVD is substantially
worse. Both sequential variants use current student samples and receive
supervision from both teachers, but in separate phases where only one teacher's gradient updates the generator at each step. The resulting
balance depends on the last teacher: Video $\rightarrow$ MV yields
better synchronization, while MV $\rightarrow$ Video achieves lower
FID and FVD.
Full achieves lower FVD and FVD-V than both orders with fewer
student-training iterations. These results suggest that applying both constraints to the same generated sample at each step is more effective than accumulating them across separate phases.

\vspace{-0.5mm}
\paragraph{Multi-view teacher.}
We independently vary the teacher construction and supervision
positions while retaining video-teacher supervision. 
Extending image-only supervision
from the initial latent position to all 21 positions improves synchronization but degrades
visual quality. With the causal-latent multi-view teacher, the same extension
improves both quality and synchronization. Over all latent-time
positions, the adapted teacher also outperforms the image-only teacher
across all reported metrics. These results show that causal-latent adaptation
enables broader multi-view supervision to improve synchronization while
preserving video quality.

\vspace{-0.5mm}
\paragraph{Generator design and initialization.}
Restricting the adapter's cross-view attention to the same latent time
position yields pixel correspondence close to that of Full, but causes
severe flickering between frames despite retaining the per-view temporal
path. This highlights the importance of direct interaction across both
time and views for temporal consistency. Changing only the student
initialization from the multi-view teacher to Wan worsens all reported metrics
under the same training budget. Longer training substantially narrows
the gap, but Full still performs better across all reported metrics with fewer
student-training iterations, demonstrating the value of multi-view
initialization for efficient student optimization.

\vspace{-0.5mm}
\paragraph{Branch-aware student scores.}
\label{sec:branch-aware-score}
Estimating both objectives from a single joint score forward degrades all metrics,
with a pronounced drop in video quality. Both this variant and
Full use a shared fake-score model; Full estimates a separate score
for each readout distribution. The results support matching each
teacher score with the corresponding student score within a shared model.

\vspace{-1mm}
\subsection{Application}
\label{sec:applications}

\vspace{-0.5mm}
\paragraph{Action-conditioned multi-view world modeling.}
\label{sec:application-action}
To extend the framework beyond text conditioning, we apply it to a pretrained
TA2V backbone. We retain its action pathway, add the Geometry-Aware Adapter,
and distill both teachers into TA2MV. A shared world-frame trajectory is
converted into camera-local controls, enabling four synchronized views
conditioned on one action trajectory. This extension transfers the same recipe
to action-conditioned multi-view world modeling.

\vspace{-1mm}
\section{Conclusion}

\textsc{MultiLive} unifies video and multi-view priors through on-policy dual-teacher matching, without synchronized multi-view video data or explicit 3D reconstruction.
It concurrently enforces temporal and cross-view consistency, achieving strong quality and efficient four-view generation in four denoising steps.
The same recipe further extends to action-conditioned multi-view world modeling.
Without synchronized multi-view videos to supervise the joint distribution directly, \mbox{\textsc{MultiLive}} couples temporal and multi-view distributions on the same sample. This already outperforms \mbox{SynCamMaster}, trained on synthetic multi-view videos, in quality and synchronization (Table~\ref{tab:main-results}), and offers a strong starting point for joint supervision once such data are available (Appendix~\ref{app:limitations}).

\clearpage
\bibliographystyle{iclr2027_conference}
\bibliography{references}

\clearpage
\appendix

\section{Related Work}
\label{app:related-work}
\subsection{Multi-View Video Generation}
Recent video diffusion models have extended text-to-video generation from a
single camera stream to synchronized camera rigs. One line of work directly
models a joint view--time grid, using cross-view attention, synchronized
generation windows, or camera-conditioned modules to couple dynamic content
across viewpoints~\citep{kuang2024cvd,bai2024syncammaster,xu2024cavia,wang20254real,li2024vividzoo,wu2025cat4d,xie2024sv4d,yao2024sv4d2,sun2026stereo,fourdiffusion2024, huang2025animax}.
These methods make cross-view correspondence an explicit part of generation,
but they usually depend on synchronized multi-view video, synthetic 4D
training data, or mixed training sources that only partially cover the desired
joint distribution. A related set of camera-controlled video methods learns to
control viewpoint motion or camera trajectories for a single generated
video~\citep{he2024cameractrl,motionctrl2023,camco2024,cami2v2024}. These
methods provide useful camera-control mechanisms, but they do not directly
generate a synchronized set of calibrated videos. \textsc{MultiLive} instead
generates all views jointly while avoiding synchronized multi-view video
training data: the same on-policy student sample is supervised as per-view
videos by a video teacher and as synchronized view sets by a multi-view teacher.

\subsection{Video Re-Rendering}
Video re-rendering and novel-view video synthesis methods take an observed or
generated source video and synthesize target camera views. Some approaches
combine off-the-shelf video diffusion models with estimated geometry or 3D
proxies to move a video through a target camera path~\citep{park2026zero4d,jeong2025reangle,ren2025gen3c,bai2025recammaster,yang2026neoverse,fiebelman2026mv}.
Recent novel-view synthesis systems further propose geometry priors or video
generation priors for sparse-view or large-baseline camera
transitions~\citep{vivid1to32023,viewcrafter2024, sun2024splatter, uniworldview2025,nvsasvideocompletion2024}.
These methods are effective when a source video is available, and they can
preserve source content while synthesizing new viewpoints. However, their
outputs inherit the source-view choice and can be affected by depth, geometry,
or occlusion errors; independently re-rendered targets may also lack global
coordination across the entire camera rig. \textsc{MultiLive} addresses a
different setting: it generates the complete calibrated multi-view video from
text and camera poses without privileging any source view.

\subsection{Diffusion Distillation and Teacher Composition}
Diffusion distillation reduces sampling cost by training a student generator to
match a teacher distribution in fewer denoising steps. Distribution matching
distillation (DMD) optimizes a distribution-level objective rather than
imitating a full teacher trajectory~\citep{yin2024onestep,yin2024improved}, and
recent work adapts distribution matching, consistency learning, and transition
matching to efficient video
generation~\citep{videodmd2024,transitionmatching2026,admd2025,dataforcing2026,codmd2026}.
A separate direction combines complementary generative priors, for example by
composing video and multi-view diffusion scores for dynamic 3D content
generation~\citep{yang2025diffusion}.
\textsc{MultiLive} differs from test-time score composition and single-teacher
video distillation. It trains one camera-aware few-step generator with two
branch-matched distribution-matching objectives: a video branch transfers the
temporal prior of a pretrained video model~\citep{wan2025}, while a multi-view
branch transfers synchronized-view geometry from a camera-conditioned
multi-view teacher~\citep{gao2024cat3d}. The shared fake-score model estimates
the current student distribution in both readout spaces, allowing the two
teachers to supervise different branch-level readouts of the same generated
multi-view video.

\section{Algorithmic Details}
\label{app:algorithm}
\newcounter{algline}
\newcounter{suppalgorithm}
\newcommand{\algline}[2][0]{\stepcounter{algline}{\hangindent=3em\hangafter=1\noindent\makebox[2.3em][r]{\thealgline\hspace{0.5em}}\hspace{#1em}#2\par}}

Let $\hat X_0\in\mathbb R^{B\times C\times(TV)\times H\times W}$ use
time-major order $(t,v)$. The branch-level readouts satisfy
$\mathcal R_{\mathrm{vid}}(X)\in\mathbb R^{(BV)\times C\times T\times H\times W}$
and
$\mathcal R_{\mathrm{mv}}(X)\in\mathbb R^{(BT)\times C\times V\times H\times W}$.
These operators realize the main-text readouts:
$\mathcal R_{\mathrm{vid}}(\hat X_0)\equiv\hat{\mathbf X}_0^{\mathrm{vid}}$ and
$\mathcal R_{\mathrm{mv}}(\hat X_0)\equiv\hat{\mathbf X}_0^{\mathrm{mv}}$.
The former groups each view into a temporal trajectory, while the latter
concatenates the synchronized view sets at all $T$ latent-time positions
along the batch axis. In the paper,
latent-time indices are one-based; the implementation uses the equivalent
zero-based indices.
The teacher and fake-score model process this concatenated batch with shared
parameters.
For implementation, the model outputs are converted to $x_0$ space for the
DMD and fake-score losses; let $d_b$ and $y_b$ denote the fake-score and
teacher outputs in this space. The symbol
$\operatorname{sg}$ denotes stop-gradient and $\varepsilon=10^{-6}$ is a numerical
stabilizer. During training, the rollout exits at a uniformly sampled step
of the four-step SDE schedule. Its prefix is detached, and only the student
forward at the sampled exit step carries the generator gradient.
Specifically, $D_\phi^{\mathrm{vid}}$ and $D_\phi^{\mathrm{mv}}$ denote
branch-matched forwards of the same network: the former uses the video-native
per-view temporal layout, while the latter uses the branch-level synchronized-view
layout and camera metadata. They share the single parameter set $\phi$ and
produce separate branch predictions.

For $b\in\{\mathrm{vid},\mathrm{mv}\}$, let
$\Delta_b=d_b-y_b$ be the $x_0$-prediction residual of branch $b$, and let
$\rho_b=(\operatorname{mean}|x_0^b-\operatorname{sg}[y_b]|+\varepsilon)^{-1}$.
This residual is proportional to the main-text score residual $\mathbf r_b$;
the factor is absorbed into $w_{\mathrm{vid}}$ and $w_{\mathrm{mv}}$.
The DMD update uses $g_b=\rho_b\operatorname{sg}[\Delta_b]$ and
\begin{equation}
\mathcal L_b^{\mathrm{DMD}}=\frac12\|x_0^b-\operatorname{sg}[x_0^b-g_b]\|_2^2.
\end{equation}
The fake-score update uses the resulting $x_0$ prediction and the loss
$\mathcal L_b^{x_0}=\frac12\|d_b-\operatorname{sg}[x_0^b]\|_2^2$.
The implementation averages squared errors over elements within each branch.

\begin{center}
\fbox{\begin{minipage}{0.96\linewidth}\small
\setcounter{algline}{0}\refstepcounter{suppalgorithm}\label{alg:dual-teacher}
\textbf{Algorithm 1: Dual-teacher multi-view DMD~\citep{yin2024onestep,yin2024improved}.}\par\smallskip
\textbf{Input:} frozen $\mathsf T_{\mathrm{vid}},\mathsf T_{\mathrm{mv}}$; trainable generator $G_\theta$ and one shared fake-score model $D_\phi$; noise kernel $\Psi$; weights $(\lambda_{\mathrm{vid}},\lambda_{\mathrm{mv}})$; period $K$.\par
\textbf{Output:} $G_\theta$.\par\smallskip
\algline{$G_\theta,D_\phi\leftarrow\operatorname{copy}(\mathsf T_{\mathrm{mv}})$; keep $G_\theta,D_\phi$ trainable; freeze $\mathsf T_{\mathrm{vid}},\mathsf T_{\mathrm{mv}}$.}
\algline{$D_\phi^{\mathrm{vid}}(\cdot)\leftarrow D_\phi(\cdot;\mathrm{video})$ and $D_\phi^{\mathrm{mv}}(\cdot)\leftarrow D_\phi(\cdot;\mathrm{multi\mbox{-}view})$; both forwards share $\phi$.}
\algline{\textbf{for} $n=1,2,\ldots$ \textbf{do}}
\algline[1]{Sample $(c,\Pi)\sim p_{\mathrm{data}}$, $z,\epsilon\sim\mathcal N(0,I)$, $\tau\sim p_{\tau}$, and $k\sim\operatorname{Unif}\{1,\ldots,4\}$.}
\algline[1]{$\hat X_0\leftarrow\operatorname{Rollout}_k(G_\theta,z,c,\Pi)$; detach the rollout prefix and retain generator gradients only at exit step $k$.}
\algline[1]{$\hat X_{\tau}\leftarrow\Psi_{\tau}(\hat X_0,\epsilon)$; this noised sample is shared by both updates.}
\algline[1]{$x_0^{\mathrm{vid}}\leftarrow\mathcal R_{\mathrm{vid}}(\hat X_0)$; $x_{\tau}^{\mathrm{vid}}\leftarrow\mathcal R_{\mathrm{vid}}(\hat X_{\tau})$.}
\algline[1]{$x_0^{\mathrm{mv}}\leftarrow\mathcal R_{\mathrm{mv}}(\hat X_0)$; $x_{\tau}^{\mathrm{mv}}\leftarrow\mathcal R_{\mathrm{mv}}(\hat X_{\tau})$; the readout concatenates all $T$ latent-time positions.}
\algline[1]{\textbf{if} $n\bmod K=0$ \textbf{then}\quad\textit{// student update}}
\algline[2]{$d_{\mathrm{vid}}\leftarrow\operatorname{sg}[D_\phi^{\mathrm{vid}}(x_{\tau}^{\mathrm{vid}},\tau,c)]$;
$y_{\mathrm{vid}}\leftarrow\operatorname{sg}[\mathsf T_{\mathrm{vid}}(x_{\tau}^{\mathrm{vid}},\tau,c)]$.}
\algline[2]{$d_{\mathrm{mv}}\leftarrow\operatorname{sg}[D_\phi^{\mathrm{mv}}(x_{\tau}^{\mathrm{mv}},\tau,c,\Pi)]$;
$y_{\mathrm{mv}}\leftarrow\operatorname{sg}[\mathsf T_{\mathrm{mv}}(x_{\tau}^{\mathrm{mv}},\tau,c,\Pi)]$.}
\algline[2]{$\Delta_{\mathrm{vid}}\leftarrow d_{\mathrm{vid}}-y_{\mathrm{vid}}$; $\Delta_{\mathrm{mv}}\leftarrow d_{\mathrm{mv}}-y_{\mathrm{mv}}$; set $g_b\leftarrow \rho_b\operatorname{sg}[\Delta_b]$.}
\algline[2]{$\mathcal L_\theta\leftarrow\lambda_{\mathrm{vid}}\mathcal L_{\mathrm{vid}}^{\mathrm{DMD}}+\lambda_{\mathrm{mv}}\mathcal L_{\mathrm{mv}}^{\mathrm{DMD}}$;
$\theta\leftarrow\operatorname{AdamStep}(\theta,\nabla_\theta\mathcal L_\theta)$.}
\algline[1]{\textbf{else}\quad\textit{// fake-score update}}
\algline[2]{$\bar x_0^b\leftarrow\operatorname{sg}[x_0^b]$ and $\bar x_{\tau}^b\leftarrow\operatorname{sg}[x_{\tau}^b]$ for $b\in\{\mathrm{vid},\mathrm{mv}\}$; freeze $\theta$.}
\algline[2]{$\mathcal L_\phi^{\mathrm{vid}}\leftarrow\frac12\|D_\phi^{\mathrm{vid}}(\bar x_{\tau}^{\mathrm{vid}},\tau,c)-\bar x_0^{\mathrm{vid}}\|_2^2$;}
\algline[2]{$\mathcal L_\phi^{\mathrm{mv}}\leftarrow\frac12\|D_\phi^{\mathrm{mv}}(\bar x_{\tau}^{\mathrm{mv}},\tau,c,\Pi)-\bar x_0^{\mathrm{mv}}\|_2^2$;
$\phi\leftarrow\operatorname{AdamStep}(\phi,\nabla_\phi(\mathcal L_\phi^{\mathrm{vid}}+\mathcal L_\phi^{\mathrm{mv}}))$.}
\algline{\textbf{end if}}\algline{\textbf{end for}}
\end{minipage}}
\end{center}

We use $K=5$, $(\lambda_{\mathrm{vid}},\lambda_{\mathrm{mv}})=(1,1)$, and four SDE steps.

\section{Adapter and Teacher Construction Details}

\subsection{Geometry-Aware Adapter Implementation}
\label{app:adapter-details}
At block $\ell$, features use time-major order $(t,v,h,w)$. The Wan path
reorders them into one sequence per camera, applies the original self-attention
with its $T/H/W$ rotary encoding, and restores the joint order. The adapter
uses dedicated query, key, and value projections over the flattened
$T\times V\times H\times W$ grid; its output projection maps the residual
back into the backbone feature space.

Let $\boldsymbol\Pi=\{(\mathbf K_v,\mathbf E_v)\}_{v=1}^{V}$, where
$\mathbf K_v\in\mathbb R^{3\times3}$ and
$\mathbf E_v\in\mathbb R^{4\times4}$ are intrinsics and homogeneous
world-to-camera extrinsics. Following Wan's $T/H/W$ channel partition,
PRoPE~\citep{li2025cameras} replaces the adapter's $T$-axis rotary block
with a camera-transformed block and retains the $H/W$ rotary blocks.
For $\mathbf P_v=\operatorname{diag}(\mathbf K_v,1)\mathbf E_v$, we apply
\begin{equation}
\mathbf q_{v,\mathrm{cam}}\leftarrow\mathbf P_v^\top\mathbf q_{v,\mathrm{cam}},
\qquad
\mathbf k_{v,\mathrm{cam}}\leftarrow\mathbf P_v^{-1}\mathbf k_{v,\mathrm{cam}}.
\end{equation}
Values receive no camera-dependent transformation after projection.
The implementation uses the normalized extrinsics described in
Appendix~\ref{app:implementation} in place of $\mathbf E_v$.

At insertion, adapter query, key, and value projections and query/key
normalization parameters are copied from the base attention. The residual
output projection and its bias are initialized to zero, preserving the
backbone function at insertion. Full subsequently loads compatible pretrained
adapter parameters through this interface.

\subsection{Causal-Latent Teacher Training}
\label{app:teacher-details}
Following the camera-conditioned multi-view setup of CAT3D~\citep{gao2024cat3d},
each sample contains synchronized images, a text condition, and calibrated
cameras. Each image is repeated along time and encoded by the native causal
Wan VAE. At each training step, we sample $q\sim\operatorname{Unif}\{1,\ldots,T\}$
and collect position $q$ from all views to form $\mathbf Z_q$; the same
position is used across views. We perturb this set as
$\mathbf Z_\tau^{(q)}=\Psi_\tau(\mathbf Z_q,\boldsymbol\epsilon)$ and train
$F_{\bar\omega,\psi}$ to predict $\boldsymbol\epsilon-\mathbf Z_q$ using the
main-text flow-matching objective. Only the Geometry-Aware Adapter is updated;
the Wan backbone, VAE, and text encoder remain frozen. The trained model is
then frozen for distillation, where it supervises synchronized student slices
at all latent positions. Data sampling and training settings are specified
in Appendix~\ref{app:implementation}.

\section{Training and Implementation Details}\label{app:implementation}
We build \textsc{MultiLive} on Wan2.1-T2V-1.3B with four camera views.  The
student packs its latent video in time-major order as
$\hat X_0\in\mathbb R^{B\times16\times84\times60\times104}$, corresponding
to $T=21$ latent-time positions and $V=4$ views at $480\times832$ pixels.
The causal video VAE therefore decodes 21 latent positions into 81 RGB
frames. The multi-view teacher is trained on calibrated multi-view images
randomly sampled from DL3DV with a camera clip interval of 24: for each
sample, the loader randomly chooses a scene, start frame, temporal direction,
and four-view camera clip. The four views share the caption associated with
the first selected frame. The teacher uses the position-specific latent representation described in
the main paper. At each teacher-training iteration, the latent-time position
$q$ is sampled uniformly from $\{1,\ldots,21\}$. Position $q=1$ is the
first-frame latent, while $q>1$ are later-frame latents; sampling all
positions trains the teacher to supervise the complete student sequence.
Images are
bicubically resized to the target resolution without cropping and their RGB
values are mapped to $[-1,1]$. We use world-to-camera extrinsics and normalize
focal lengths and principal points by the corresponding image width and
height. Writing each extrinsic as $[R_v\mid t_v]$, we compute
$\mathbf o_v=-R_v^{\top}t_v$, $\bar{\mathbf o}=V^{-1}\sum_v \mathbf o_v$,
$\mathbf o'_v=(\mathbf o_v-\bar{\mathbf o})/\max_u\|\mathbf o_u-\bar{\mathbf o}\|_2$, and
$t'_v=-R_v\mathbf o'_v$; rotations and intrinsics are unchanged. We use
$\mathbf K_v\in\mathbb R^{3\times3}$, and the PRoPE camera subspaces
$\mathbf q_{v,\mathrm{cam}},\mathbf k_{v,\mathrm{cam}}\in\mathbb R^4$ are column
vectors. The normalized
homogeneous matrix used by PRoPE is $E'_v=\begin{bmatrix}R_v&t'_v\\0&1\end{bmatrix}$,
obtained from the main-text calibrated extrinsics $\mathbf E_v$. During distillation, the multi-view branch readout concatenates the
synchronized view sets from all 21 positions of the student's causal-latent grid.

The training procedure has two stages.  We first train the Geometry-Aware
Adapter for 10{,}000 iterations while keeping the Wan backbone, VAE, and text
encoder fixed; the resulting multi-view teacher is then frozen.  The video
teacher is the pretrained Wan video model.  We initialize both the student
generator $G_\theta$ and the shared fake-score model $D_\phi$ from the
multi-view teacher and distill them for 2{,}000 iterations. Both stages use
eight A800 GPUs, with per-GPU batch sizes of four for teacher training and
one for distillation. The shared $D_\phi$ uses branch-matched
forwards for the video and multi-view readouts, while the two teachers remain
frozen throughout distillation.

During distillation, one generator update is performed every $K=5$ iterations
and the other four iterations update $D_\phi$.  We use equal branch weights
$(\lambda_{\mathrm{vid}},\lambda_{\mathrm{mv}})=(1,1)$.
The generator uses a four-step SDE rollout from pure noise. For the rectified-flow
noise kernel, $\Psi_{\tau}(X,\epsilon)=(1-\tau)X+\tau\epsilon$. Its configured
time list is $(1000,750,500,250,0)$, followed by the shifted-time transform
with shift 5 and clipping to $[0.001,0.999]$. The same renoised sample is
shared by both branches. Classifier-free guidance with scale 5 is applied to
the two teacher predictions; student and fake-score forwards use conditional
predictions. The diffusion time for each DMD/$x_0$ update is sampled
at each training iteration from the shifted-uniform distribution on
$[0.001,0.999]$ with shift 5, and this same $\tau$ is used by both branches;
it is distinct from the four-step rollout grid. We use AdamW with learning
rate $10^{-5}$, betas
$(0,0.999)$, weight decay $0.01$, bfloat16 arithmetic, and random seed 42.
At inference, the model jointly generates four 81-frame views at 480P and
16 FPS without classifier-free guidance in the student rollout.

\section{Evaluation Protocol and Baseline Implementation}\label{app:evaluation}

\textbf{Evaluation setup.}
We evaluate all methods on the same 100 prompts sampled from MovieGenBench.
\textsc{MultiLive}, ReCamMaster, and NeoVerse use one four-view camera rig per
prompt, sampled from the SynCamVideo validation set, and are evaluated on four
81-frame views at $480\times832$ and 16~FPS.
SynCamMaster is a native two-view model. For each prompt we independently
sample an official supported camera pair from the SynCamVideo validation set,
and we report quality and efficiency on that two-view output only.
We do not stitch multiple passes into four views: unpaired views would not
have been denoised together, which would understate its cross-view consistency.
The re-rendering baselines use a source view generated by \textsc{MultiLive}
under the same prompt and the same four-view target cameras.
Camera poses are stored as world-to-camera matrices, with intrinsics normalized
by image width and height, and are then converted to each method's official
input interface.
The centered-radius translation used by PRoPE
(Section~\ref{app:implementation}) applies only to \textsc{MultiLive}; it is
not applied to the baseline inputs.
For ReCamMaster, target poses are expressed relative to the source view
(source = identity).

\textbf{Aggregation across views.}
Per-view metrics (FID, FVD, CLIP-T, CLIP-F) are computed on each view
independently and averaged over the views of that method: four views for
\textsc{MultiLive}, ReCamMaster, and NeoVerse, and two views for SynCamMaster.
Cross-view metrics (Mat.\ Pix., FVD-V, CLIP-V) are computed on every unordered
pair of views and averaged: $\binom{4}{2}=6$ pairs for the four-view methods
and the single pair for SynCamMaster.
NFE counts the denoising steps of one native pass and does not double for
classifier-free guidance.
Latency is the wall-clock time of a two-view generation, including text
encoding, denoising, and VAE decoding, and excluding model loading.
For \textsc{MultiLive} this is a two-view forward of the joint generator; for
SynCamMaster it is the native two-view pass; for ReCamMaster and NeoVerse it is
the time to re-render two views independently, while NFE remains the step count
of a single pass.

\textbf{Camera accuracy.}
We obtain camera pose estimates from VGGT~\citep{wang2025vggt} and
evaluate RotErr and TransErr by comparing the estimated and target
relative poses.

\textbf{SynCamMaster.}
We use the official code release built on Wan2.1-T2V-1.3B. It generates
two views jointly in a fixed 81-frame window with the default 50-step
denoising schedule and classifier-free guidance scale 5.0.

\textbf{ReCamMaster.}
We use the official code and checkpoint. The source video is a randomly
selected view from \textsc{MultiLive}'s output for the same prompt.
Using the same source content for both re-rendering baselines ensures
that output differences reflect re-rendering capability rather than
variation in source quality. Following MV-Forcing~\citep{fiebelman2026mv}, we use an adapted checkpoint for the
non-overlapping first-frame setting. Target camera poses are expressed
relative to the source view (source = identity). The method re-renders
each of the four target views independently.

\textbf{NeoVerse.}
We use the official 14B implementation with the distilled few-step LoRA.
Inference runs four denoising steps; classifier-free guidance is
distilled into the model and not applied at inference. All other
settings follow the official configuration. The method takes the same
source video as ReCamMaster and the four target camera trajectories as
input, and re-renders all four target views independently.

\section{Ablation Study Details}\label{app:ablations}

Unless noted, every variant uses the same frozen video teacher, the same frozen
multi-view teacher (Geometry-Aware Adapter trained for 10{,}000 iterations on
DL3DV), and the same fake-score topology, noise schedule, and optimizer as
\textsc{MultiLive}. We change one factor at a time. Distillation variants use
four SDE steps.

\textbf{Training arrangement.}
Mixed-data SFT alternates DL3DV four-view images (clip interval 24) and
Koala-36M 81-frame videos with equal probability. It trains for 20{,}000 steps
so that wall-clock time on the same eight A800 GPUs matches \textsc{MultiLive}
distillation, and is evaluated at 50 inference steps. The learning rate is
$10^{-5}$ with linear decay and 500 warmup steps. This isolates how the two
priors are combined---mixed-data supervision versus on-policy dual-teacher
matching---rather than the optimizer-step count.

Single-teacher variants keep \textsc{MultiLive}'s architecture and
initialization but set the unused branch weight to zero
($\lambda_{\mathrm{mv}}=0$ or $\lambda_{\mathrm{vid}}=0$).
Sequential variants run one teacher-only phase for 2{,}000 steps, then the
other for 2{,}000 steps. The shared fake-score model is not reset; only the
branch weights change. Even with twice as many student updates, applying the
two constraints in separate phases remains worse than matching both teachers
on the same sample at each step.

\textbf{Multi-view teacher.}
We cross teacher construction with supervision support, keeping video-teacher
distillation. The image-only teacher is trained for 10{,}000 steps on
synchronized DL3DV images using the same causal Wan VAE. Each image is
encoded in the same way as the first frame of a video: one frame is mapped to
one latent frame, without temporal downsampling. It does not use the
causal-latent construction of Section~\ref{sec:mv-prior-construction}. At
distillation time, student latents are passed in without conversion.
However, every student latent position after the first compresses four
frames, a form this teacher never sees during training. We evaluate it at
$s=1$ and at all $T=21$ positions. A causal-latent teacher restricted to
$s=1$ uses \textsc{MultiLive}'s multi-view teacher but reads out only the first
latent position. Causal-latent supervision of all $T$ positions is
\textsc{MultiLive}. Appendix~\ref{app:add-ablation} further compares an
interface-aligned image-only teacher.

\textbf{Generator design and initialization.}
Same-time attention replaces the adapter's joint 4D attention over all
$TVHW$ tokens with independent 3D attention over $VHW$ tokens at each latent
time. Only the student's computation changes. Both settings use the same
frozen multi-view teacher, which scores the multi-view readout one latent time
at a time; with $T=1$, joint 4D attention and same-time attention compute the
same function. The same holds for the multi-view branch of the fake-score
model, whose video branch uses only the original Wan path and bypasses the
adapter; its initialization is also identical in both settings. The student is
the only model that generates the full $T\times V$ grid at once, so the
comparison isolates the effect of the student's attention pattern.

Wan initialization changes only the student and fake-score start point: both
are initialized from the Wan backbone with function-preserving adapter
insertion. The frozen multi-view teacher remains the 10k Geometry-Aware
Adapter. We evaluate this at 2{,}000 and 5{,}000 steps with the same
learning-rate schedule as \textsc{MultiLive}.

\textbf{Student-score estimation.}
The single-forward variant keeps the shared parameters $\phi$ but drops the
branch-matched readout split. One joint forward over the packed grid produces
a single score field, which is then sliced into video and multi-view
components. Each branch's DMD loss pairs its teacher with the corresponding
slice. The two readout distributions differ, so this shared field is not a
score of $p_{\theta}^{\mathrm{vid}}$ or $p_{\theta}^{\mathrm{mv}}$.

\section{Application Details}\label{app:applications}
For the world-model application, we initialize the multi-view teacher from
Wan2.2-TI2V-5B. The teacher is trained on randomly sampled four-view DL3DV image groups with scene-level
captions. We freeze the Wan backbone and train the multi-view adapter for
20{,}000 steps using AdamW with learning rate $10^{-4}$, betas $(0.9,0.95)$,
weight decay $10^{-6}$, 1{,}500 warm-up steps, gradient clipping at 1.0, and
bfloat16 training on eight A800 GPUs. Unlike Section~\ref{sec:mv-prior-construction}, the teacher uses the static-image VAE
path, independent noise for the four view slots, and uniform sampling on the
native Wan flow-matching timestep grid. Each sample randomly selects a scene
and a circular four-frame clip with interval 24; images are resized to
$480\times832$ and paired with a scene-level static caption. Camera centers
follow the teacher's centered-radius normalization while rotations and
intrinsics are preserved.

We then apply the dual-teacher distillation procedure described in the main
paper to obtain TA2MV. The model jointly generates four views with 21
latent-time positions, corresponding to 81 RGB frames at $480\times832$ and
24~FPS. Latents are packed in time-major order, with joint input shape
$[B,48,84,30,52]$. The action sequence contains one text control per
latent-time position. The frozen text encoder produces at most 16 action
tokens per position; explicit time IDs select the tokens, which are injected
by frame-aligned action cross-attention in transformer blocks 0--14. For a
shared world-frame trajectory, we construct one camera-local control
sequence per view and route it with the corresponding view tokens. The
training loader randomly samples the camera rig together with each clip. In
the world-aligned setting, a shared camera trajectory is converted to
view-local controls using the sampled rig before quantization, with the
resulting controls aligned to the causal $1+4$ latent aggregation used by
TA2V. No image condition is used.

We use four SDE sampling steps with shifted time list
$(1000,750,500,250,0)$ and shift 5. Teacher predictions use
classifier-free guidance with scale 5, while student and fake-score
forwards are conditional. We use equal branch weights
$(\lambda_{\mathrm{vid}},\lambda_{\mathrm{mv}})=(1,1)$; one student update is followed by four fake-score
updates. The student and fake-score models use AdamW with learning rate
$10^{-5}$, betas $(0,0.999)$, weight decay $0.01$, bfloat16 arithmetic,
batch size one per GPU, eight A800 GPUs, and seed 42.
Qualitative results are available on our project page (\url{https://vast-eden.ai/?p=multilive}).

\section{Limitations and Future Work}
\label{app:limitations}

MultiLive is designed to transfer complementary video and multi-view priors into one efficient generator. This design allows all views to be produced jointly in a few steps, while the limited denoising budget can make camera-control precision depend on the difficulty of the camera configuration. Since the transferred priors are learned from 2D images and videos, the resulting scene representation is shaped by their visual regularities rather than by an explicit 3D/4D reconstruction objective. The two teachers provide complementary supervision for temporal evolution and cross-view agreement. Together, they offer a practical approximation to the broader space--time--view structure, while some dependencies that involve both dimensions remain only indirectly constrained. Because both objectives are applied to the same jointly generated sample, 4D attention can exchange information across time and views, and on-policy distillation repeatedly reinforces their consistency. Future work can allocate the few-step budget adaptively for demanding camera configurations, and can further couple the two complementary priors on the same generated sample as stronger video and multi-view teachers become available, to improve camera control and long-range consistency while retaining the efficiency of joint generation.

\section{Additional Results}
\label{app:additional}

This appendix reports additional experiments. Unless noted, all settings
follow Appendix~\ref{app:evaluation}.

\subsection{Motion Dynamics}
\label{app:add-motion}

We measure motion with VBench Dynamic Degree~\citep{huang2024vbench} and Flow
Score. Following EvalCrafter~\citep{liu2023evalcrafter}, Flow Score is the mean
RAFT~\citep{teed2020raft} optical-flow magnitude over all pixels and adjacent
frame pairs. Wan refers to the pretrained video teacher, and MV
teacher only is the corresponding variant in Table~\ref{tab:ablation}.

As shown in Table~\ref{tab:add-motion}, \textsc{MultiLive} closely matches Wan
and is far more dynamic than SynCamMaster. Without the video teacher (MV
teacher only), motion drops sharply. The video teacher constrains the temporal
distribution of each view, and thus preserves the motion prior of the
pretrained video model.

\begin{table}[ht]
\centering
\caption{\textbf{Motion dynamics.}}
\label{tab:add-motion}
\small
\begin{tabular}{@{}lcc@{}}
\toprule
Method & Dynamic Degree $\uparrow$ & Flow Score $\uparrow$ \\
\midrule
SynCamMaster & 0.257 & 0.52 \\
Wan & 0.548 & 3.40 \\
MV teacher only & 0.027 & 0.69 \\
\textsc{MultiLive} & 0.526 & 3.21 \\
\bottomrule
\end{tabular}
\end{table}

\subsection{Comparison under Identical Cameras and 3D Reconstruction}
\label{app:add-samecam}

To remove differences in viewpoint separation and overlap, two of
\textsc{MultiLive}'s four views use exactly the camera pair sampled for
SynCamMaster, and the other two are randomly sampled. All metrics are computed
on these two shared views only. To evaluate 3D consistency more directly, both
methods go through the same reconstruction pipeline: we reconstruct the scene
from the two generated views and evaluate the reconstruction with PSNR,
SSIM~\citep{wang2004ssim}, and LPIPS~\citep{zhang2018lpips}.

\begin{figure}[ht]
\centering
\includegraphics[width=\linewidth]{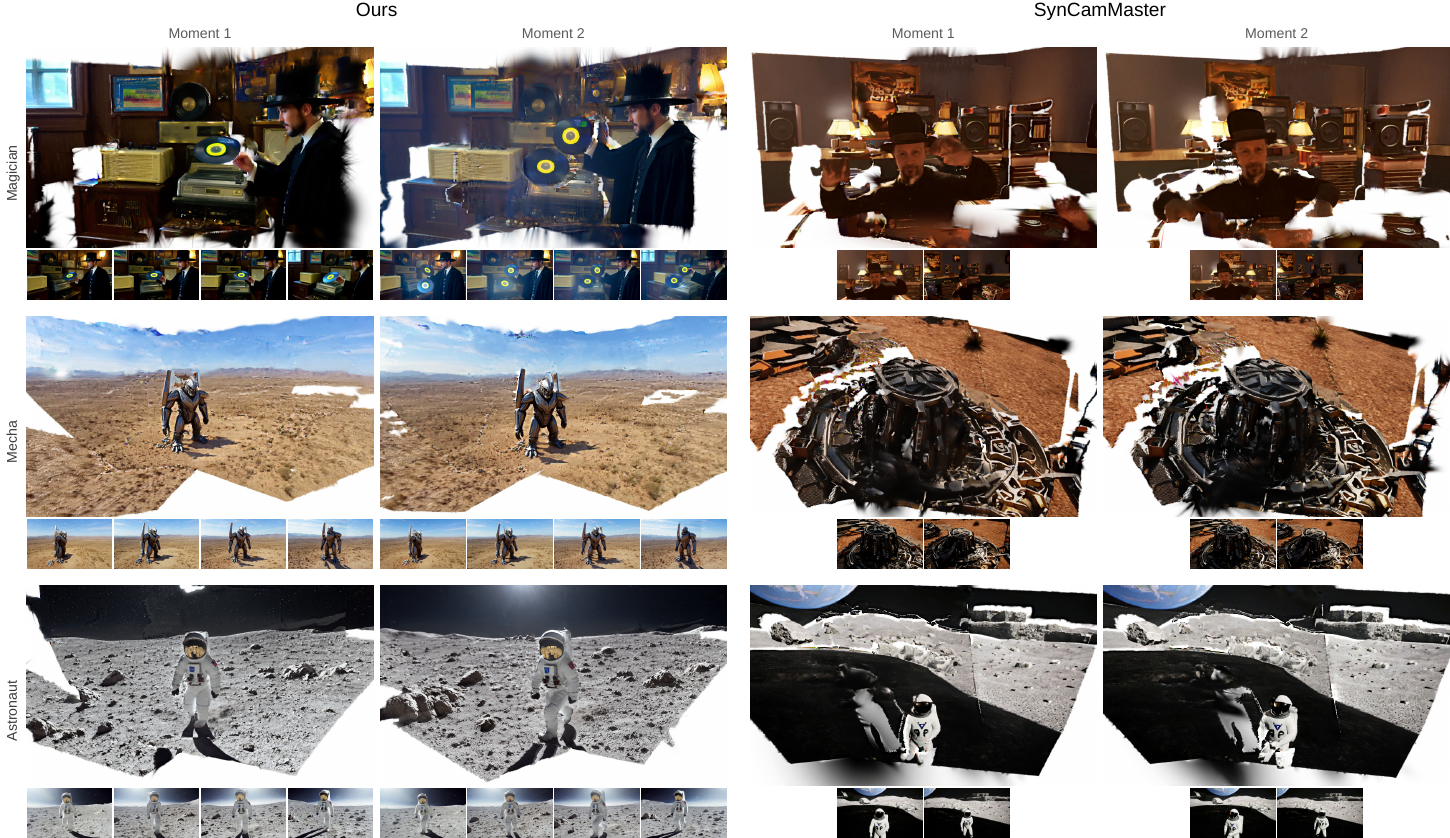}
\caption{\textbf{Qualitative 3D reconstruction.} At each of two moments, we
reconstruct the scene from the views generated at that moment, which are
shown below each reconstruction. Each method uses all of its generated views:
four for \textsc{MultiLive} and two for SynCamMaster, its native output.}
\label{fig:add-recon}
\end{figure}

As shown in Table~\ref{tab:add-samecam}, \textsc{MultiLive} keeps its overall
advantage over SynCamMaster under identical cameras, especially in visual
quality and view synchronization. It also achieves better reconstruction
quality on all three metrics, indicating that its generated views are more
consistent with a single 3D scene.
Figure~\ref{fig:add-recon} shows qualitative reconstructions:
\textsc{MultiLive} yields coherent scenes, while SynCamMaster's reconstructions
show distorted geometry and visible artifacts.

\begin{table}[ht]
\centering
\caption{\textbf{Comparison under identical cameras.} Both methods are
evaluated on the same camera pair. PSNR, SSIM, and LPIPS evaluate the 3D
reconstruction from the two generated views.}
\label{tab:add-samecam}
\small
\setlength{\tabcolsep}{3pt}
\resizebox{\linewidth}{!}{%
\begin{tabular}{@{}lcccc|cc|ccc|ccc@{}}
\toprule
& \multicolumn{4}{c|}{Per-View Quality}
& \multicolumn{2}{c|}{Camera Accuracy}
& \multicolumn{3}{c|}{View Synchronization}
& \multicolumn{3}{c}{3D Reconstruction} \\
\cmidrule(lr){2-5}\cmidrule(lr){6-7}\cmidrule(lr){8-10}\cmidrule(lr){11-13}
Method
& FID $\downarrow$ & FVD $\downarrow$ & CLIP-T $\uparrow$ & CLIP-F $\uparrow$
& RotErr $\downarrow$ & TransErr $\downarrow$
& Mat.\ Pix.\ (K) $\uparrow$ & FVD-V $\downarrow$ & CLIP-V $\uparrow$
& PSNR $\uparrow$ & SSIM $\uparrow$ & LPIPS $\downarrow$ \\
\midrule
SynCamMaster
& 131.34 & 129.18 & 26.23 & 99.45 & 8.22 & 19.32
& 213.76 & 57.97 & 89.82 & 19.33 & 0.734 & 0.242 \\
\textsc{MultiLive}
& 111.12 & 111.94 & 30.18 & 99.22 & 14.00 & 14.35
& 438.42 & 33.83 & 97.71 & 19.94 & 0.760 & 0.223 \\
\bottomrule
\end{tabular}}
\end{table}

\subsection{Additional Ablations}
\label{app:add-ablation}

Table~\ref{tab:add-ablation} reports three additional comparisons.

\textbf{Score composition.} To test whether learned distillation is needed, we
compose the same two teachers at inference without training. At every
denoising step, the video teacher predicts a velocity
$\mathbf u_{\mathrm{vid}}$ on the frames of each view, and the multi-view
teacher predicts $\mathbf u_{\mathrm{mv}}$ on the views at each time. The
sample is updated with
$\mathbf u = w\,\mathbf u_{\mathrm{vid}} + (1-w)\,\mathbf u_{\mathrm{mv}}$,
$w=0.5$, for 50 steps with classifier-free guidance on both teachers.
Although it uses the same priors, composition falls behind mainly in video
quality and camera accuracy, and a two-view generation takes 554.44~s, versus
38.12~s for \textsc{MultiLive}. Since both teachers write into the sample at
every step, the camera-agnostic video teacher weakens camera control, and the
multi-view teacher, which handles each time step independently, weakens
temporal coherence. \textsc{MultiLive} instead matches each teacher in its own
readout space, so the student learns one distribution that satisfies both.

\textbf{Interface-aligned image-only teacher.} The image-only teacher in
Table~\ref{tab:ablation} receives student latents without conversion
(Appendix~\ref{app:ablations}). Here we align its interface: student latents
are decoded to pixels, and every frame is encoded separately in the same way
as the first frame of a video. The teacher's target is then decoded and
re-encoded into the student's latent space, which avoids backpropagating
through the VAE. The causal-latent teacher performs on par with or slightly
better than this aligned variant, while being much simpler: it works directly
in the student's latent space and needs no decoding or re-encoding at each
step, which also makes training $2.4\times$ faster.

\textbf{Separate fake-score models.} We replace the shared fake-score model
with two separate models, one per branch. The two variants perform on par, so
the gain of branch-specific forwards in Table~\ref{tab:ablation} comes from the
separate forwards rather than from parameter sharing. We share the model for
simplicity and efficiency.

\begin{table}[ht]
\centering
\caption{\textbf{Additional ablations.} Score composition is training-free and
uses the same two teachers as \textsc{MultiLive}. Training time is measured per
iteration on the same hardware.}
\label{tab:add-ablation}
\small
\setlength{\tabcolsep}{3pt}
\resizebox{\linewidth}{!}{%
\begin{tabular}{@{}lcccc|cc|ccc|cc@{}}
\toprule
& \multicolumn{4}{c|}{Per-View Quality}
& \multicolumn{2}{c|}{Camera Accuracy}
& \multicolumn{3}{c|}{View Synchronization}
& \multicolumn{2}{c}{Cost} \\
\cmidrule(lr){2-5}\cmidrule(lr){6-7}\cmidrule(lr){8-10}\cmidrule(lr){11-12}
Variant
& FID $\downarrow$ & FVD $\downarrow$ & CLIP-T $\uparrow$ & CLIP-F $\uparrow$
& RotErr $\downarrow$ & TransErr $\downarrow$
& Mat.\ Pix.\ (K) $\uparrow$ & FVD-V $\downarrow$ & CLIP-V $\uparrow$
& NFE $\downarrow$ & Train (s/iter) $\downarrow$ \\
\midrule
Score composition
& 118.97 & 137.44 & 27.22 & 96.90 & 26.23 & 36.56
& 285.95 & 25.32 & 97.25 & 50 & -- \\
Image-only, all $T$ (aligned)
& 116.67 & 113.01 & 29.02 & 99.05 & 13.83 & 15.19
& 400.30 & 24.83 & 97.30 & 4 & 61.77 \\
Separate fake-score models
& 114.45 & 113.40 & 30.77 & 99.66 & 14.47 & 15.72
& 452.76 & 24.57 & 98.04 & 4 & 26.13 \\
\midrule
Full \textsc{MultiLive}
& 114.67 & 111.32 & 30.67 & 99.69 & 13.18 & 18.21
& 443.26 & 24.79 & 97.91 & 4 & 25.37 \\
\bottomrule
\end{tabular}}
\end{table}

\subsection{Multi-View Teacher versus Student}
\label{app:add-teacher}

The multi-view teacher trains only the adapter on top of the frozen Wan
backbone, so it can generate both multi-view images and multi-view videos
directly. We evaluate it with 50 denoising steps and compare it with
\textsc{MultiLive} under matched conditions. For images, we compare it with
the first frame of each view generated by \textsc{MultiLive}.

As shown in Table~\ref{tab:add-teacher}, the teacher achieves low camera error
and high cross-view consistency, providing a strong geometric prior. This prior
is well transferred to the student: on images, the student is comparable to the
teacher in cross-view consistency, and on videos it clearly surpasses the
teacher. The teacher only learns cross-view consistency within a single time
step, so its consistency degrades when it generates whole videos. During
distillation, however, it only scores the student one time step at a time,
which is exactly what it does well.

The multi-view teacher offers more precise camera control, but this comes at
the price of more denoising steps and less dynamic motion. Bringing such camera
precision to few-step generation is a promising direction for future work.

\begin{table}[ht]
\centering
\caption{\textbf{Multi-view teacher versus student.} Image rows compare the
teacher's multi-view images with the first frame of \textsc{MultiLive}'s views;
video-only metrics are omitted for them.}
\label{tab:add-teacher}
\small
\setlength{\tabcolsep}{2.5pt}
\resizebox{\linewidth}{!}{%
\begin{tabular}{@{}lcccccc|cc|ccc|cc@{}}
\toprule
& \multicolumn{6}{c|}{Per-View Quality and Motion}
& \multicolumn{2}{c|}{Camera Accuracy}
& \multicolumn{3}{c|}{View Synchronization}
& \multicolumn{2}{c}{Efficiency} \\
\cmidrule(lr){2-7}\cmidrule(lr){8-9}\cmidrule(lr){10-12}\cmidrule(lr){13-14}
Method
& FID $\downarrow$ & FVD $\downarrow$ & CLIP-T $\uparrow$ & CLIP-F $\uparrow$
& Dyn.\ Deg.\ $\uparrow$ & Flow Score $\uparrow$
& RotErr $\downarrow$ & TransErr $\downarrow$
& Mat.\ Pix.\ (K) $\uparrow$ & FVD-V $\downarrow$ & CLIP-V $\uparrow$
& NFE $\downarrow$ & Lat.\ (s) $\downarrow$ \\
\midrule
\multicolumn{14}{@{}l}{\textit{Images}} \\
MV teacher
& 128.85 & -- & 30.35 & -- & -- & -- & 5.62 & 11.55
& 187.33 & -- & 97.68 & 50 & 12.38 \\
\textsc{MultiLive} (first frame)
& 135.06 & -- & 30.11 & -- & -- & -- & 12.52 & 13.64
& 187.70 & -- & 97.30 & 4 & -- \\
\midrule
\multicolumn{14}{@{}l}{\textit{Videos}} \\
MV teacher
& 116.88 & 137.54 & 29.23 & 99.71 & 0.215 & 1.07 & 6.89 & 12.05
& 328.15 & 62.54 & 95.17 & 50 & 801.40 \\
\textsc{MultiLive}
& 114.67 & 111.32 & 30.67 & 99.69 & 0.526 & 3.21 & 13.18 & 18.21
& 443.26 & 24.79 & 97.91 & 4 & 38.12 \\
\bottomrule
\end{tabular}}
\end{table}

\subsection{Cost and Scalability}
\label{app:add-scale}

\textbf{Training and inference cost.} Both teachers are frozen and run only
forward passes, without gradients or optimizer states. In the default setting
(four views, 81 frames), a training iteration takes 25.37~s with 42.0~GiB peak
memory, and distillation converges in 2{,}000 iterations. The teachers are used
only during training; at inference, only the student runs, in four steps
without classifier-free guidance.

\textbf{Sequence length.} The joint attention and both readouts are defined for
any number of views $V$ and latent times $T$. In practice, the frame count is
set by the video teacher, whose scores are most reliable within its
pretraining length; we therefore use 81 frames, following Wan. With a video
teacher pretrained on longer videos, the same recipe applies to longer
sequences.

\textbf{Numbers of views and frames.} We train \textsc{MultiLive} with two or
four views and 33 or 81 frames, and also apply the default four-view model to
eight views at inference without retraining. As shown in
Table~\ref{tab:add-scale}, \textsc{MultiLive} performs consistently across the
trained settings. Cross-view consistency improves with more views: Mat.\ Pix.\
rises and FVD-V drops from two to four to eight views, since jointly generated
views constrain one another. The eight-view result also shows that
\textsc{MultiLive} generalizes beyond the number of views seen in training.

\begin{table}[ht]
\centering
\caption{\textbf{Different numbers of views and frames.} Latency and peak
memory are measured for generating all views at inference.}
\label{tab:add-scale}
\small
\setlength{\tabcolsep}{3pt}
\resizebox{\linewidth}{!}{%
\begin{tabular}{@{}cccccc|cc|ccc|cc@{}}
\toprule
& & \multicolumn{4}{c|}{Per-View Quality}
& \multicolumn{2}{c|}{Camera Accuracy}
& \multicolumn{3}{c|}{View Synchronization}
& \multicolumn{2}{c}{Inference} \\
\cmidrule(lr){3-6}\cmidrule(lr){7-8}\cmidrule(lr){9-11}\cmidrule(lr){12-13}
Views & Frames
& FID $\downarrow$ & FVD $\downarrow$ & CLIP-T $\uparrow$ & CLIP-F $\uparrow$
& RotErr $\downarrow$ & TransErr $\downarrow$
& Mat.\ Pix.\ (K) $\uparrow$ & FVD-V $\downarrow$ & CLIP-V $\uparrow$
& Lat.\ (s) $\downarrow$ & Peak Mem.\ (GiB) $\downarrow$ \\
\midrule
2 & 33
& 114.64 & 113.52 & 29.80 & 99.71 & 14.25 & 19.23
& 370.75 & 32.02 & 96.34 & 10.62 & 18.4 \\
2 & 81
& 112.33 & 109.61 & 30.47 & 98.87 & 16.67 & 16.94
& 387.54 & 36.49 & 97.02 & 38.12 & 18.6 \\
4 & 33
& 117.56 & 114.63 & 30.68 & 99.78 & 14.26 & 16.55
& 429.91 & 25.62 & 97.96 & 26.96 & 18.5 \\
4 & 81 (default)
& 114.67 & 111.32 & 30.67 & 99.69 & 13.18 & 18.21
& 443.26 & 24.79 & 97.91 & 89.65 & 22.8 \\
\midrule
8 (trained on 4) & 81
& 121.93 & 131.64 & 29.31 & 98.87 & 12.33 & 15.71
& 467.02 & 22.27 & 96.98 & 348.14 & 31.5 \\
\bottomrule
\end{tabular}}
\end{table}

\end{document}